\documentclass[letterpaper, 10 pt, conference]{ieeeconf}
\IEEEoverridecommandlockouts
\usepackage[utf8]{inputenc}
\usepackage{multirow}
\usepackage{cite}
\usepackage{amsmath,amssymb,amsfonts}
\usepackage{algorithmic}
\usepackage{graphicx}
\usepackage{textcomp}
\usepackage{xcolor}
\usepackage{bm}
\usepackage{url}
\usepackage{subcaption}
\usepackage[font=small]{caption}
\usepackage{balance}
\usepackage{xfrac}

\usepackage{eso-pic}
\newcommand{\mycopyrighttext}{%
  \footnotesize
  \noindent
  \textcopyright~2026 IEEE. Personal use of this material is permitted.
  Permission from IEEE must be obtained for all other uses, in any current
  or future media, including reprinting/republishing this material for
  advertising or promotional purposes, creating new collective works,
  for resale or redistribution to servers or lists, or reuse of any
  copyrighted component of this work in other works.\\
  IEEE 29th International Conference on Intelligent Transportation Systems (ITSC 2026) - September 15-18, 2026 - Naples, Italy.
}

\AtBeginDocument{%
  \AddToShipoutPicture*{%
    \AtPageUpperLeft{%
      \put(55, -40){%
        \parbox{\dimexpr\textwidth-4pt\relax}{\raggedright \mycopyrighttext}
      }%
    }
  }
}
\title{\LARGE \bf SL-MAP: Leveraging Subjective Logic\\ for Hierarchical HD Map Assessment in Autonomous Driving}

\author{
    \parbox{\textwidth}{%
        \centering
        Stefan Orf$^{1}$, Oliver Conder$^{1}$, Sven Ochs$^{1}$, Marc René Zofka$^{1}$ and J. Marius Z\"ollner$^{1,2}$%
    }%
    \thanks{
        $^{1}$FZI Research Center for Information Technology, 76131 Karlsruhe, Germany \texttt{\{orf, conder, ochs, zofka, zoellner\}@fzi.de}
    }
    \thanks{
        $^{2}$Applied Technical-Cognitive Systems, Karlsruhe Institute of \mbox{Technology}, 76131 Karlsruhe, Germany
    }
}

\begin{document}

\maketitle
\thispagestyle{empty}
\pagestyle{empty}

\begin{abstract}
Among the most crucial components of autonomous driving (AD) are high-definition (HD) maps. HD maps can be feature-based or rasterized, each with its own advantages. Many elements of the AD system rely on their functionality. Failures there could lead to efficiency loss or, worse, to reduced safety. Thus, the AD system must be aware of faults within the map. This article presents a method for recognizing different faults in feature-based maps and for deriving an overall functionality statement. Three different fault categories, each with a different detection technique, are presented. Topological faults refer to failures that concern the structure and connection of map elements. Geometrical faults in map elements are recognized through their unusual shape. By using external data in the form of grid maps, contextual faults are detected. Subjective logic (SL) plays an essential role in the presented method, as it allows for modelling opinions by explicitly defining an uncertainty via the absence of knowledge. This article shows that different methods for deriving opinions can be used to reflect HD map functionality. Special emphasis is placed on the novel determination of uncertainties via bootstrap resampling. By application of SL operators, an overall functionality statement is hierarchically derived from the individual assessments for the different fault classes. Evaluation on public and local datasets demonstrates the feasibility of this approach by analyzing individual fault detections separately and examining them collectively within a hierarchical framework.
\end{abstract}

\section{Introduction}
\label{sec:introduction}
HD maps play an important role in AD. They provide information about the environment crucial to the driving task. Multiple components of the AD system rely on HD maps. Localization systems use the provided information to achieve highly accurate positioning; perception tasks may correlate their view with the map for validation; and path planning algorithms use this information to plan a safe and efficient trajectory. Road geometry, traffic rules, and occupied regions are key examples of information provided by HD maps. Semi-static and sometimes even dynamic information may also be incorporated, such as the current traffic situation, detours, parking space availability, and traffic light states. This information is provided in different forms, where the primary types are feature-based and grid maps. Features are typically geometric primitives, like points or polylines, whereas grid maps provide a rasterized view.

Since many downstream components in an AD system rely on HD maps, their trustworthiness and correctness are key. Inaccuracies or evidential faults in the map may inhibit the driving task and ultimately dramatically reduce vehicle safety. Thus, it is crucial to verify and assess the map's correctness. Moreover, maps may be broken in certain areas, but be intact everywhere else. A detailed assessment of the map's elements is desirable. AD systems may then avoid relying on these elements, fix them online when needed, drive with increased caution, or avoid these areas altogether. An assessment of HD maps must provide a measure of the correctness of the map's elements. Here, this measure is called the \emph{functionality} of the HD map or its elements. Moreover, fault type is valuable information. This article aims to provide methods for detecting different faults in HD maps while aggregating this information hierarchically, allowing detection of individual faulty elements and their respective fault types. The presented techniques are tailored towards lanelet (llet) maps \cite{bender_lanelets_2014}, but are easily adaptable to other feature-based HD maps.

This article, first, presents related work in the field of map assessment for AD in Sec.~\ref{sec:related_work}. The fundamental building blocks and methods crucial for understanding this article are presented in Sec.~\ref{sec:fundamentals}. In Sec.~\ref{sec:map_assessment}, the map assessment concept is presented with a following evaluation in Sec.~\ref{sec:evaluation} and an outlook in Sec.~\ref{sec:conclusion}.

\section{Related Work}
\label{sec:related_work}
The current state of the art in fault identification in HD maps can be divided into map validation and verification. Map validation considers only information contained within the map, whereas map verification also uses external data for evaluation. Using external data enables the identification of issues that were not discovered during validation, e.g., outdated maps resulting from environmental changes.

Map validation has received little attention in the research community. The available research on this subject primarily focuses on specific aspects of HD maps. Maierhofer et al. \cite{maierhofer_map_2023} present a formalized framework for error detection and correction in HD maps. A set of formalized specifications builds the base of the framework. These can be, e.g., that road elements must have unique IDs or that a llet's successor/predecessor must share its initial and final vertices. The map is checked against specifications and, if necessary, corrected using an associated repair function. The approach's primary emphasis lies on detecting the correct topology and orientation of lanelets (llets) relative to one another. The approach presented here follows this work by explicitly detecting topological faults (see Sec.~\ref{sec:topological_faults}). Other research on map verification by Beck et al. \cite{beck2012inconsistency} focuses on detecting and resolving inconsistencies in the traffic regulation elements of the map. With predefined rules and an encoding of map requirements using answer set programming, semantic errors are detected. Schwab and Kolbe \cite{schwab2022validation} present an approach that focuses on the geometry of map elements. Using publicly available data, they ensured the smoothness and continuity of transitions between consecutive road segments by defining thresholds. Contrary, the approach presented here uses outlier detection techniques to identify geometric faults (Sec.~\ref{sec:geometric_faults}).

A broader field is map verification, which uses additional information sources to detect errors. Hartmann et al. \cite{hartmann2014robust} proposed a deep neural network capable of detecting lane geometry deviations ahead of the vehicle by comparing sensor data with the map. Error handling can then be performed before the vehicle reaches the error point. While the focus of the present work lies on the detection of llets with faulty geometry based on their anomalies, \cite{hartmann2014robust} aims to detect deviating geometries using additional sensor data. Another approach for map verification is proposed by Fabris et al. \cite{fabris2019online}. With a convolutional neural network approach and image pairs of the surrounding map and combined sensor data, high-level features are extracted. These are then used to train a binary classification model. Although the approach in this article also uses grid maps, it does not employ neural networks. It determines correctness based on the distribution of occupancy probability in/around the lane (see Sec.~\ref{sec:contextual_faults}).

In the literature, there are a few approaches for error detection using SL. Griebel et al. \cite{griebel_kalman_2020} present an SL-based approach for a self-assessing Kalman filter. Also, Griebel et al. \cite{griebel_self-assessment_2022} applied SL to single-object tracking in clutter to conduct a self-assessment. Wodtko et al. \cite{wodtko_conflict_2024} also use SL to handle conflicts in time-dependent trust networks. SL is further applied in the literature for self-assessment in grid map fusion for motion planning by Schumann et al. \cite{schumann2024self} and for sensor synchronization by Wodtko et al. \cite{wodtko2024self}.
There is also work from the authors of this article on fault detection of localization systems using SL presented at IAVVC 2025~\cite{orf2025online}.

\section{Fundamentals}
\label{sec:fundamentals}

This section provides a short introduction to the core principles used in this article. Llet maps are considered for this work due to their widespread usage in AD (see Sec.~\ref{sec:lanelet_maps}). Grid maps that are used as the external information source are introduced in Sec.~\ref{sec:grid_maps}. The core of the hierarchical assessment is built on SL, whose core principles and necessary operators are presented in Sec.~\ref{sec:fundamentals_subjective_logic}. Lastly, the outlier detection techniques used are given in Sec.~\ref{sec:outlier_detection}.

\subsection{Lanelet Maps}
\label{sec:lanelet_maps}
The concept of llets, first introduced by Bender et al. \cite{bender_lanelets_2014} and refined by Poggenhans et al. \cite{poggenhans_lanelet2_2018}, provides a map representation of road networks tailored for autonomous driving. A llet map comprises points, linestrings, llets, areas, and regulatory elements, each assigned a unique ID. Points represent geographic coordinates in 3D space, while linestrings are polylines defined by ordered point sequences. Llets model segments of unidirectional traffic flow bounded by left and right linestrings (typically lanes). Bidirectional roads are represented using two llets with reversed border definitions. Llets may intersect, particularly at junctions, and can also represent bike lanes, pedestrian zones, or rail segments. This paper focuses on llets as atomic units of automotive traffic lanes, within which traffic regulations and topological properties remain constant. Llets may also include additional data, such as traffic rules, street names, and border types, indicating possible lane changes.
\subsection{Grid Maps}
\label{sec:grid_maps}

Occupancy grid maps are widely used for environmental representation in robotics (e.g. \cite{moravec1985high}). This approach divides the environment into a grid of uniformly sized cells aligned with the ground plane. Each cell is considered either free or occupied. By applying Bayesian filters to sensor data (typically LiDAR data), the model assigns a probability to each cell, indicating the likelihood of occupancy. While implementations of occupancy grid maps with different features exist, for the map assessment, occupancy grids incorporating probabilistic values alongside a dedicated unknown state are employed in this work.

\subsection{Subjective Logic}
\label{sec:fundamentals_subjective_logic}

SL is an extension to probabilistic logic \cite{josang_subjective_2016}. Basic elements are \emph{opinions} $\omega_X^A$ over a random variable $X$ that are assigned to an \emph{owner} $A$. The opinion $\omega_X^A$ defines a \emph{belief} mass $\bm{b}_X: \mathbb{X} \rightarrow [0,1]$ over a given \emph{domain} $\mathbb{X}$ with dimensionality $k = |\mathbb{X}|$ that indicates the degree of $X$ being in the respective state. Novelty comes through an explicit uncertainty measure $u_X \in [0,1]$ that expresses the uncertainty of $A$ in its statement. Prior knowledge can be modeled as a \emph{base rate} $\bm{a}_X$. For simplicity, the base rate in this article is set to $a_X(i) = 1 / k$ with $i = 1 \dots n$ if not stated otherwise. SL requires additivity of $u_X + \sum_{i\in\mathbb{X}}\bm{x}_X(i) = 1$ and $\sum_{i\in\mathbb{X}}\bm{a}_X(i) = 1$. An opinion is then defined as $\omega_X^A = (\bm{b}_X, u_X, \bm{a}_X)$. In the special case of $k=2$: $\omega_X^A = (b_X, d_X, u_X, a_X)$, where $b_X$ and $d_X$ indicate the belief mass for the two states belief and disbelief. The base rate $a_X$ is then only specified for the belief state. A bijective mapping between an opinion and a Dirichlet probability density function (PDF) is described in \cite{josang_subjective_2016}, where its variance corresponds to the uncertainty (see Fig.~\ref{fig:uncertainty_modelling}). 

In SL, opinions can be combined and altered using various operators, enabling the creation of new opinions. With \emph{normal multiplication} \cite{josang_subjective_2016} two opinions $\omega_X, \omega_Y$ defined on different random variables $X\in\mathbb{X}, Y\in\mathbb{Y}$ with cardinalities $k, n$ are fused into an opinion $\omega_{XY}$ that is defined on the joint random variable $X\cdot Y \in \mathbb{X}\times\mathbb{Y}$ with cardinality $k\cdot n$. Normal multiplication is defined only if $X$ and $Y$ are independent. Effectively, $\omega_{XY}$ is then defined over all possible state combinations of $X$ and $Y$.

Deduction allows for conditional reasoning of an opinion $\omega_{Y||X}$ from $\omega_X$. This is achieved by the deduction operator $\omega_{Y||X} = \omega_X\circledcirc \bm{\omega}_{Y|X}$, where $X\in\mathbb{X}, Y\in\mathbb{Y}$ are random variables with $k = |\mathbb{X}|, n = |\mathbb{Y}|$ \cite{josang_subjective_2016}. In this article, the deduction operator is used to hierarchically aggregate functionality statements. Functionality statements of child nodes, e.g., statements on a road element regarding different fault categories, are first multiplied ($\omega_X$) and then deduced to a combined statement on the road element ($\omega_{Y|X}$). The set $\bm{\omega}_{Y|X} = \{\omega_{Y|x_i} | i = 1,\dots k\}$ guides the deduction by defining an conditional opinion $\omega_{Y|x_i}$ for each state of $X$.

Calculations for SL concepts are omitted from this brief overview. The reader is referred to \cite{josang_subjective_2016} for an in-depth explanation of SL topics. An online demonstration tool \cite{josang_subjective_2020} is also a helpful resource for understanding SL concepts. 
There also exists an implementation of SL with multiple operators in C++, together with Python bindings, by the authors themselves, called \emph{SUBJ} \cite{orf_subj_2025}. The presented concepts were implemented using the SUBJ library.

\subsection{Outlier Detection}
\label{sec:outlier_detection}
Outlier detection aims to identify observations that deviate significantly from the majority of a dataset. Hawkins \cite{outlier_definition} defined an outlier as "an observation which deviates so much from the other observations as to arouse suspicions that it was generated by a different mechanism."
This definition captures the core idea of outlier detection: normal data arises from a correct mechanism, while anomalous data stems from a different, possibly faulty one. Thus, outlier detection helps identify data produced by a defective mechanism.
Outlier detection is often conducted in an unsupervised learning setting, eliminating the need for labeled data. 

Isolation Forest \cite{iforest}, or iForest, is a proximity-based algorithm for unsupervised outlier detection. 
It employs an ensemble of isolation trees (iTrees), operating on the premise that anomalies are more prone to isolation due to their rarity and distinctiveness from "normal" data. An iTree is a binary tree that recursively partitions the data until each partition contains a single datapoint or all datapoints in a partition have equal values. Each node of the iTree splits the dataset by a randomly selected attribute and split value. As anomalies are susceptible to isolation, fewer partitioning steps are necessary on average to isolate them. 

Another measure for the outlier-ness of data points, the local outlier factor \cite{lof} (LOF), which utilizes density and distance measures to assign each instance an outlier factor based on how isolated the point is with respect to the local neighborhood. 
Due to its nearest-neighbor-based approach, LOF excels at detecting local outliers in datasets with varying densities.

\section{Map Assessment}
\label{sec:map_assessment}
The assessment method presented provides a hierarchical perspective on the AD map's functionality. Although a llet map is used here, the concept can easily be adapted to other map types that model piecewise, drivable lane or road geometry. %
The hierarchical approach of forming an overall map assessment by checking different functionality properties of each llet enables online and offline assessment.

This concept identifies three fault categories. Topological faults (Sec.~\ref{sec:topological_faults}) are errors in the connection of llets and, thus, affect the overall llet graph. A faulty llet graph limits AD vehicles' ability to find routes through the lane network. The concept classifies faults in a single llet into two categories: those that depend on its shape (Sec.~\ref{sec:geometric_faults}) and those that rely on external information (Sec.~\ref{sec:contextual_faults}). The map assessment relies on SL, which provides a comprehensible approach encoding the degree of functionality for each fault category in standardized assessment statements. Furthermore, SL allows hierarchical combination of these statements to yield unified assessments for individual llets and an overall functionality statement for the complete map (Sec.~\ref{sec:subjective_logic_interface}).

\subsection{Topological Faults}
\label{sec:topological_faults}
Llets must follow strict rules to be used for AD. A llet consists of two boundaries, represented by polylines. Due to merging and diverging lanes, different llets are used to model the complete road layout. Llets can have multiple successors and predecessors, which form the overall llet graph. Topological faults arise when connections are missing or incorrect, or when boundary polylines are incorrect. Similar to \cite{maierhofer_map_2023}, these errors are detected when specific predefined conditions are not met.

A llet $L = (l, r)$ is defined by exactly one left and one right borderline $l$ and $r$. Polylines model the borderlines, i.e. $l = (p_l^{[0]}, p_l^{[1]},\dots, p_l^{[n]})$ and $r = (p_r^{[0]}, p_r^{[1]},\dots, p_r^{[m]})$, with $p = (x,y) \in \mathbb{R}^2$. Consecutive llets must be connected through their borderlines. The following statement expresses connection of two llets $L_v = (l_v, r_v)$ and $L_w = (l_w, r_w)$:
\begin{equation}
\begin{aligned}
\label{eq:llet_consecutive}
L_v \rightarrow L_w \Leftrightarrow p_{l_v}^{[n]} = p_{l_w}^{[0]} \land p_{r_v}^{[m]} = p_{r_w}^{[0]}.
\end{aligned}
\end{equation}
Note that $l$ or $r$ is defined in forward order without loss of generality. Also, a llet can have multiple successors and predecessors. Llets have a direction that is defined by their left and right boundaries.

\subsubsection{Invalid Number of Boundaries}
\label{sec:invalid_number_of_boundaries}
Since a llet must consist of exactly two boundaries, the functionality of a single llet, in terms of the number of boundaries, is given only when two boundaries are present. The corresponding belief is then maximal and $0.0$ otherwise.

\subsubsection{Crossing Boundaries}
\label{sec:crossing_boundaries}
Llet borders must not cross each other, as intersecting or overlapping polylines violate the geometric integrity of the llet. A llet is considered to have crossing borders if any line segments of the different boundaries intersect:
\begin{equation}
\begin{aligned}
\label{eq:not_crossing_borders}
\overline{p_l^{[i]}, p_l^{[i+1]}} &\cap \overline{p_r^{[j]}, p_r^{[{j+1}]}} \neq \varnothing:\\
&\forall i \in [0, \dots, n-1] , \forall j \in [1, .., m-1]. 
\end{aligned}
\end{equation}
Again, the belief in the functionality of a llet regarding the crossing borders property is maximal if Eq.~\ref{eq:not_crossing_borders} holds and $0.0$ otherwise.

\subsubsection{Misconnected Boundaries}
\label{sec:misconnected_boundaries}
The direction of a llet must be preserved in its successors. For two llets $L_v = (l_v, r_v)$ and $L_w = (l_w, r_w)$, their direction is identical if their left and right boundaries are connected respectively (see Eq.~\ref{eq:llet_consecutive}). The corresponding functionality belief is then maximum or $0.0$ otherwise.

\subsubsection{Unconnected Lanelets}
\label{sec:unconnected_lanelets}
Consecutive llets are not considered connected if none or only one boundary side is joined. The intended connection is then unusable to AD algorithms, making paths unavailable or stranding the vehicle. If the right side of Eq.~\ref{eq:llet_consecutive} is not fulfilled, two llets are considered not connected. In this case, the functionality belief for properly connected llets is maximum.

\begin{figure}
    \centering
    \includegraphics[width=0.8\linewidth]{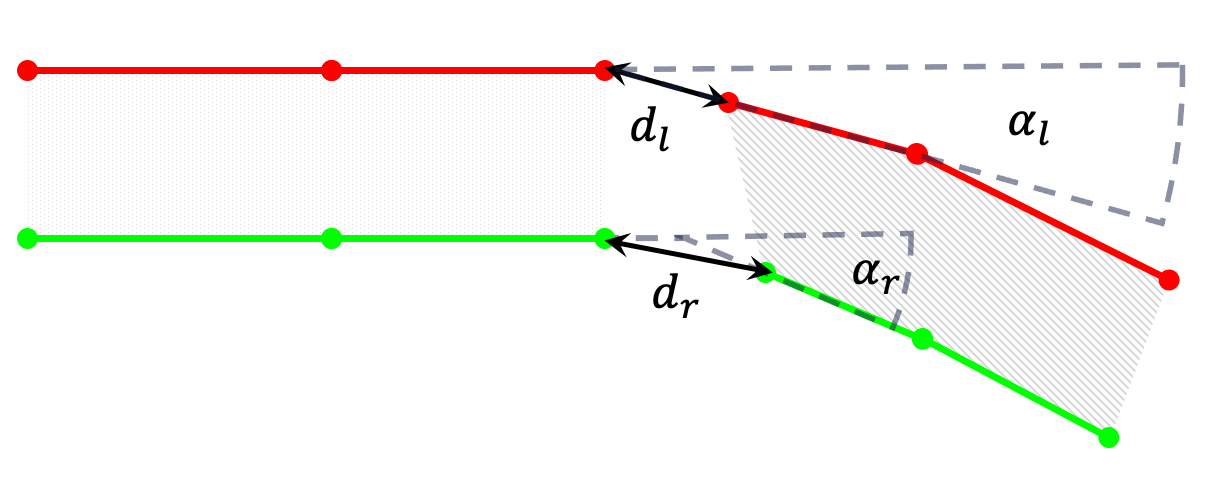}
    \caption{Two unintentionally unconnected llets with their left and right boundaries in red and green. By considering the distances $d_l, d_r$ of their boundaries' endpoints and angle differences $\alpha_l, \alpha_r$, together with a maximum distance $d_{max}$ and angle difference $\alpha_{max}$, the intended connection is determined.}
    \label{fig:unconnected_lanelet}
\end{figure}

In the special case that both boundaries of two llets are not connected, as in Eq.~\ref{eq:llet_consecutive}, an error exists only if the connection is intended. By considering the distances $d_l, d_r$ and angle differences $\alpha_l, \alpha_r$ of the left and right boundaries (as in Fig.~\ref{fig:unconnected_lanelet} of all llets in the immediate vicinity, potential successors are identified. Through the introduction of a maximum distance $d_{max}$ and angle difference $\alpha_{max}$, only intended successors are found. If this method yields a non-empty set, an error regarding unconnected llets as above exists.

\subsubsection{Opinion Formation}
\label{opinion_formation}
Differentiating between different map failures hierarchically is crucial when dealing with large maps. A map can be usable in most areas for an AD application, even when single map parts are faulty. For every llet $L$ of the map, an opinion $\omega_{L,\phi_i}$ is formed for each topological failure category (Sec.~\ref{sec:invalid_number_of_boundaries}-\ref{sec:unconnected_lanelets}). Each opinion assesses the functionality of a llet within a specific topological failure category. In total there are four topological failure categories $\omega_{L,\phi_1}$ for invalid number of boundaries (Sec.~\ref{sec:invalid_number_of_boundaries}), $\omega_{L,\phi_2}$ for crossing boundaries (Sec.~\ref{sec:crossing_boundaries}), $\omega_{L,\phi_3}$ for misconnected boundaries (Sec.~\ref{sec:misconnected_boundaries}), and $\omega_{L,\phi_4}$ for unconnected llets (Sec.~\ref{sec:unconnected_lanelets}). Topological failures are considered deterministic, which is why every $\omega_{L,\phi_i}$ is dogmatic with uncertainty $0.0$, and belief or disbelief of $1.0$, depending on the functionality or dysfunctionality of the llet $L$ regarding the topological failure categories.

\subsection{Geometric Faults}
\label{sec:geometric_faults}
In contrast to the topological map defects presented in section \ref{sec:topological_faults}, this section focuses on detecting faulty llets based on their geometrical properties. The goal is to detect llets with a faulty modeled geometry, even though they remain correctly connected topologically. Unlike predefined error cases, as in Sec.~\ref{sec:topological_faults}, geometric faults are detected by outlier detection techniques. A combination of iForest \cite{iforest} and LOF \cite{lof} algorithms is applied to assign an anomaly score to each llet. Through a data-driven mapping, this score is then transformed into an SL opinion.

\subsubsection{Anomaly Score Determination}
\label{sec:anomaly_score_determination}
By assuming that most llets are correct and faulty ones are rare, dysfunctionality correlates with anomality. An anomaly score that expresses a llet's deviation from normality is determined by applying the iForest and LOF algorithms to the set of all llets concerning specific geometric features. This approach uses the llet's border lengths, minimum and maximum border angles, minimum and maximum llet width, and curvature as geometric features.

Border lengths $g_{l_L}, g_{r_L}$ are calculated by summing the lengths of all polyline segments of the left $l_L$ and right borders $r_L$ of a llet $L$. The ratio $\chi_{g_L} = \sfrac{g_{l_L}}{g_{r_L}}$ is also used as feature for outlier detection. The minimum $\delta_{l_L,min}, \delta_{r_L,min}$ and maximum angles $\delta_{l_L,max}, \delta_{r_L,max}$ are determined over all vertices of each boundary $l_L, r_L$. Angles may take positive or negative values, depending on the orientation of the turn. Accumulated angles of the llet's center polyline $\delta_{L}^{\Sigma}$, as well as accumulated absolute angles $\delta_L^{\Sigma|\cdot|}$, are also considered. The width of a llet at each boundary vertex is the smallest Euclidean distance of this point to the opposite border. The llets' minimum $h_{L,min}$ and maximum $h_{L,max}$ widths are then the minimum and maximum widths across all boundary vertices. Again, the ratio $\chi_{h_L} = \sfrac{h_{L,min}}{h_{L,max}}$ is also considered a feature.

Based on these features, outlier scores are calculated for each llet using the iForest and LOF algorithms. For LOF, the lenghts and widths ($g_{l_L}$, $g_{r_L}$, $h_{L,min}$,  $h_{L,max}$) and minimum and maximum angles ($\delta_{l_L,min}$, $\delta_{r_L,min}$, $\delta_{l_L,max}$, $ \delta_{r_L,max}$) are used. At the same time, the iForest feature set additionally includes the ratios $\chi_{g_L}$ and $\chi_{h_L}$, as well as curvature data $\delta_{L}^{\Sigma}$ and $\delta_L^{\Sigma|\cdot|}$. These two scores are subsequently normalized (see Eq.~\ref{eq:iforest_norm} and \ref{eq:lof_norm}) and combined (Eq.~\ref{eq:score_combined}) to get a final outlier score for each llet. Let \( s^{\text{iF}}_L \) denote the raw anomaly score of llet $L$ from the iForest, and \( s^{\text{LOF}}_L \) the corresponding score from the LOF, the combined anomaly score $s_L$ is then computed by:
\begin{align}
&\hat{s}^{\text{iF}}_L = \frac{-{s}^{\text{iF}}_L - \min_M (-{s}^{\text{iF}}_M)}{\max_M (-{s}^{\text{iF}}_M) - \min_M (-{s}^{\text{iF}}_M)}, \label{eq:iforest_norm} \\[0.5em]
&\hat{s}^{\text{LOF}}_L = \frac{s^{\text{LOF}}_L - \min_M (s^{\text{LOF}}_M)}{\max_M (s^{\text{LOF}}_M) - \min_M (s^{\text{LOF}}_M)}, \label{eq:lof_norm} \\[1em]
&s_L = \tfrac{1}{2} \left( \hat{s}^{\text{iF}}_L + \hat{s}^{\text{LOF}}_L \right), \text{ with } s_L \in [0,1]. \label{eq:score_combined}
\end{align}
The resulting combined score \( s_L \) is then used as the final geometric anomaly measure for llet \( L\).

\subsubsection{Belief Mapping}
\label{sec:belief_mapping}
\begin{figure}
    \vspace{2mm}
    \centering
    \includegraphics[width=0.71\linewidth]{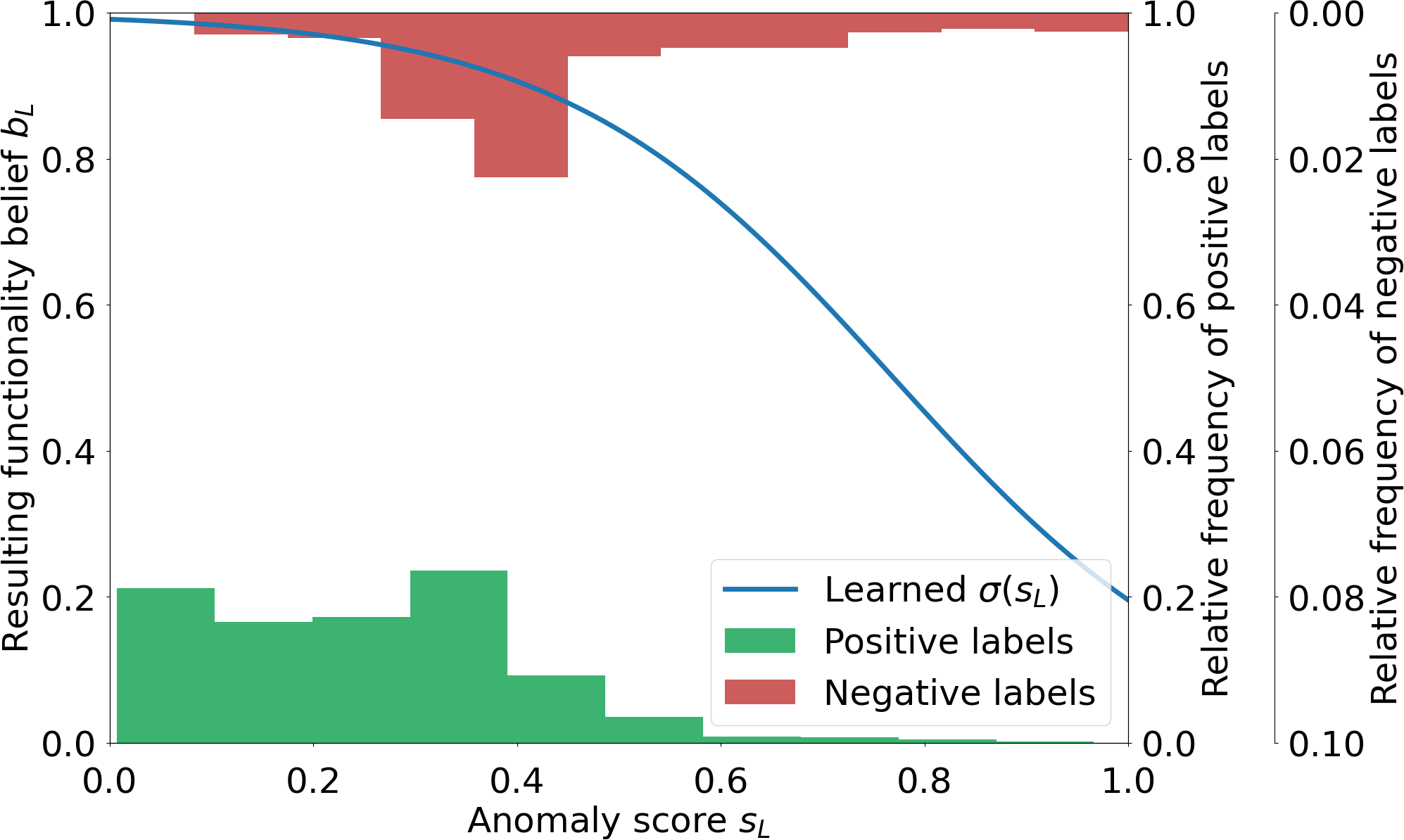}
    \caption{Mapping of anomaly score $s_L$ to functionality belief $b_L$. The mapping is achieved by logistic regression of functioning (green) and faulty (red) labeled llets with their anomaly score. The resulting sigmoid function $\sigma(s)$ is then used for the mapping.}
    \label{fig:belief_mapping}
\end{figure}

The resulting anomaly scores can be directly interpreted as beliefs about the functionality of binomial opinions. Although the combined outlier score (Eq.~\ref{eq:score_combined}) averages the iForest and LOF scores, it may not correspond to a precise functionality measure. Figure~\ref{fig:belief_mapping} shows the distribution of functioning and faulty labeled llets regarding their combined anomaly score $s$. Depending on this distribution, a large proportion of llets could receive high anomaly scores even if they are not faulty. For comparability reasons, the belief of a functionality opinion should be centered around $b = d = 0.5$. That means that for $b > 0.5$ and $d < 0.5$, it is more likely that the llet is functional and vice versa. In general, a direct mapping $b = 1-s$ and $d = s$ doesn't reflect this. Thus, a data-driven approach is applied to $s$ to arrive at a more meaningful and comparable belief.

Functionality disbelief $d$ should strictly increase with anomaly score $s$. Conversely, the functionality belief $b$ should be the inverse of $s$. Maximum functionality is indicated by $b = 1$ and $d = s = 0$. By employing binary logistic regression, a sigmoid function $\sigma(s) \in [0,1]$ is fitted to labeled llets regarding their anomaly score $s$ (see Fig.~\ref{fig:belief_mapping}). The functionality, belief, and disbelief are then set to $b = \sigma(s)$ and $\quad d = 1 - \sigma(s)$
similar to an activation function.
Note that this data-driven approach is not mandatory. A direct mapping or a custom expert-designed mapping function is also a feasible approach.

\subsubsection{Uncertainty Modelling}
\label{sec:uncertainty_modelling}
Besides providing a concise formalism for logical probabilistic reasoning, explicit modelling of uncertainty is a key advantage of SL. The uncertainty of an opinion represents the degree to which the analyst is unsure about the belief statement. The functionality belief calculation regarding geometric faults as described in Sec.~\ref{sec:belief_mapping} lacks an inherent uncertainty measure. In \ref{sec:topological_faults}, uncertainty values are always set to $0.0$, making the functionality statement dogmatic. For geometric faults, the uncertainty shouldn't be constant but should reflect the uncertainty in the anomaly score calculation. Here, a novel method to estimate opinion uncertainty is presented using bootstrap resampling.

\begin{figure}
    \vspace{2mm}
    \centering
    \includegraphics[width=0.85\linewidth]{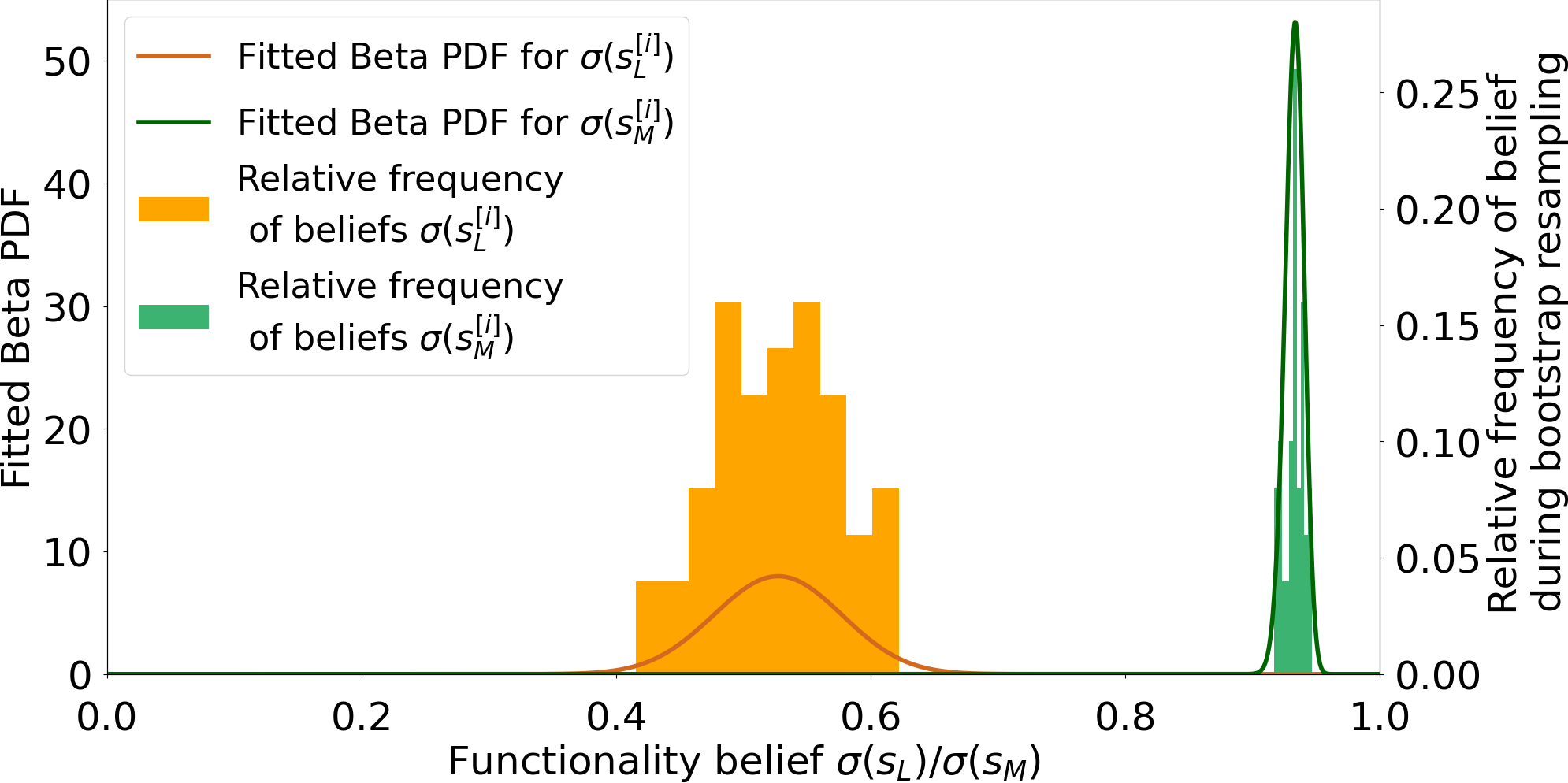}
    \caption{Modelling of opinion's uncertainty by fitting Beta PDFs to functionality belief values $\sigma(s_L^{[i]})$ (red) and $\sigma(s_M^{[i]})$ (green) obtained through bootstrap resampling for two different llets $L$ and $M$. The resulting Beta PDF parameters can then be transformed to an opinion's uncertainty (see Eqs.~\ref{eq:evidence_from_beta},~\ref{eq:mapping_to_opinion_space}), which yields $u_L = 0.020$ and $u_M = 0.002$.}
    \label{fig:uncertainty_modelling}
\end{figure}

Bootstrap resampling is used to calculate $n$ anomaly scores $s_L^{[1]}\dots s_L^{[n]}$ for each llet $L$. Since the datasets are randomly resampled, the output scores approximately reflect the variability of the anomaly score. Following the Beta binomial model from \cite{josang_subjective_2016}, the variability of the Beta PDF correlates with an opinion's uncertainty. With the values $\sigma(s_L^{[i]})$ %
fitting a Beta PDF (see Fig.~\ref{fig:uncertainty_modelling}) yields values for its $\alpha$ and $\beta$ parameters. These can then be transformed into evidence observations for functionality $h$ and dysfunctionality~$j$ with
\begin{align}
    h = \alpha - a W\;, \;\; j = \beta + (a - 1) W\ ,\label{eq:evidence_from_beta}
\end{align}
where $W$ is the non-informative prior weight, and $a$ is the base rate (see~\cite{josang_subjective_2016}). $W$ is set to $W=2$ by default in the binomial case. The direct mapping from evidence to opinion space then yields belief $b_L$, disbelief $d_L$, and uncertainty $u_L$ (\hspace{1sp}\cite{josang_subjective_2016}):
\begin{align}
    b_L\!=\!\frac{h}{W\!+\!h\!+\!j},\; d_L\!=\!\frac{j}{W\!+\!h\!+\!j},\; u_L\!=\!\frac{W}{W\!+\!h\!+\!j}\ . \label{eq:mapping_to_opinion_space}
\end{align}
Note that usually evidence or observations are mapped directly with  Eq.~\ref{eq:mapping_to_opinion_space} to an opinion. But in this case, the uncertainty would be constant for a fixed number of observations. Using the presented method of fitting a Beta PDF to resampled data, virtual evidence is generated that supports the Beta PDF, thereby reflecting the variability of the outlier detection techniques. 
The resulting values are then used to form an opinion $\omega_{L,\tau}=(b_L, d_L, u_L, a)$ that resembles the functionality of llet $L$ regarding geometric anomalies.

\subsection{Contextual Faults}
\label{sec:contextual_faults}
The techniques presented in Sec.~\ref{sec:topological_faults} and \ref{sec:geometric_faults} are solely based on the map data itself. The detection of incorrect llet placement is limited only to these approaches. Additional information is needed to assess llets' functionality fully. As contextual information, a trusted occupancy grid map is used. The llet map is compared to this grid map to classify each llet in one of four categories (\emph{free}, \emph{occupied}, \emph{incorrect}, \emph{unknown}). Llets in the free category are placed correctly and are free of obstacles, whereas llets in the occupied class are also placed correctly but are temporarily occupied. Incorrect llets are positioned incorrectly. Llets of the unknown class are located partially or entirely in unexplored regions.%

\subsubsection{Functionality Classification}
Assuming that an incorrectly placed llet contains a significant number of occupied cells, the first two cases can be easily identified. Llets of the unknown class are characterized by a large share of undiscovered cells. In contrast, llets of the free class consist almost entirely of cells with a probability of being occupied close to zero. Distinguishing between occupied but correct and incorrect llets is more subtle. The key assumption is that correctly placed llets, even if partially obstructed (e.g., by parked cars or tree branches), are typically surrounded by regions with a higher occupancy than the llet itself. Conversely, incorrectly placed llets, such as those overlapping with buildings, will not exhibit a significantly higher occupancy in their surrounding area. To formalize this comparison, a buffer region of width $h_{\text{buf}}$ is defined around each llet, excluding the llet itself and others. Then, the relative occupancy inside the llet is compared against that of its buffer.%

For each llet $L$, let $C_L$ be the set of cells within its polygonal area, and $C_L^{\text{buf}}$ be the set of cells in the surrounding buffer area. The occupancy probabilities are grouped in disjoint bins $B = \{\{-1\},\{0\}, [1,10], [11,49], [50,89], [90,99], \{100\} \}$. The feature representation is the relative share of cells in each bin $b\in B$ in the llet (Eq.~\ref{eq:feature_rep_bin_lanelet}) and its buffer (Eq.~\ref{eq:feature_rep_bin_lanelet}, with $C_L = C_L^{\text{buf}}$).
\begin{align} 
f_{L,b} &= \frac{|\{ c \in C_L \mid p(c) \in b \}|}{|C_L|}.\label{eq:feature_rep_bin_lanelet}
\end{align} 
This results in each llet being described by a feature vector:
\begin{equation} 
\label{eq:lanlet_feature_vector}
F_L = \big(f_{L,b}, f_{L,b}^{\text{buf}}\big)_{b \in B}\ .
\end{equation} 
Using these features, a Random Forest Classifier \cite{random_forest_classification} is trained on labeled data to return the probability $s_f, s_o, s_i, s_u$ of the llet belonging to the classes free, occupied, incorrect, and unknown, respectively.

\subsubsection{Opinion Mapping}
Since the four classes are disjunct and $s_f, s_o, s_i, s_u$ for the classes of the Random Forest classifier sum to one, these values can be interpreted as functionality score $s_b$ through a linear combination $s_b = s_f + 0.85 s_o + 0.5s_u$. Similar to Sec.~\ref{sec:uncertainty_modelling}, the uncertainty is estimated through bootstrap resampling. A Beta PDF is fitted to the functionality scores $s_b$, which is then transformed to $\omega_{L,\kappa}$. This opinion is then interpreted as the functionality opinion for llet $L$ regarding contextual faults.

\subsection{Hierarchical Assessment}%
\label{sec:subjective_logic_interface}
With the resulting functionality opinions for topological $\omega_{L,\phi_1}, \omega_{L,\phi_2}, \omega_{L,\phi_3}, \omega_{L,\phi_4}$, geometrical $\omega_{L,\tau}$, and contextual faults $\omega_{L,\kappa}$ a plethora of information on the functionality of a llet $L$ exists. To form a combination of these into a single functionality opinion $\omega_L$ the topological opinions are first multiplied with normal multiplication: $\omega_{L,\hat{\phi}} = \omega_{L, \phi_1}\cdot \omega_{L,\phi_2}\cdot \omega_{L,\phi_3}\cdot \omega_{L, \phi_4}$. The resulting $16$-dimensional opinion $\omega_{L,\hat{\phi}}$ is then transformed with the deduction operator to the binomial opinion $\omega_{L,\phi} = \omega_{L,\hat{\phi}} \circledcirc \bm{\omega_{L,\phi | \hat{\phi}}}$. The $16$ opinions in the set $\bm{\omega_{L,\phi|\hat{\phi}}}$ are all set to $\omega_d = (0.0, 1.0, 0.0, a)$, except for the state which corresponds to all $\omega_{L,\phi_i}$ being functional. This is the only state which will be mapped to $\omega_{b_\phi} = (1.0, 0.0, 0.0, a)$, forcing $\omega_{L,\phi}$ being functional if and only if all $\omega_{L,\phi_i}$ are functional.

The last step is then to create an opinion $\omega_L$ out of the three functionality opinions $\omega_{L,\phi}, \omega_{L,\tau}$, and $\omega_{L,\kappa}$. This is achieved by first calculating $\omega_{\hat{L}} = \omega_{L,\phi}\cdot \omega_{L,\tau}\cdot \omega_{L,\kappa}$ which forms an $8$-dimensional opinion, whose states represent all possible combinations of the binomials of the three fault categories. Again, $\omega_L = \omega_{\hat{L}} \circledcirc \bm{\omega}_{L|\hat{L}}$ is calculated through deduction. The opinions in $\bm{\omega}_{L|\hat{L}}$ are also set to $\omega_d$ for every state, except for the state that represents all of $\omega_{L,\phi}, \omega_{L,\tau}, \omega_{L, \kappa}$ being functional, which is set to $\omega_{b} = (0.7, 0.0, 0.3, a)$. The higher uncertainty is intended, as even if all failure classes report a functioning llet, there may still be errors that the model is unaware of. Through these operators, the functionality assessment opinion $\omega_L$ of a llet $L$ is generated hierarchically, with the property that $\omega_L$ is functional if and only if all individual fault assessments report functional.

\section{Evaluation}
\label{sec:evaluation}
This section first provides an evaluation of the fault detection techniques for the three different error classes individually. After that, the capabilities of the hierarchical framework that combines the various assessments are evaluated. The evaluation is performed in two stages. The open dataset Lanelet2 for nuScenes \cite{naumann2023lanelet2} (\emph{nuScenes dataset}) is used to demonstrate the widespread applicability of our approach for failure detection. This public HD map contains $15,981$ llets in four test sites (Boston Seaport, Singapore Holland Village, Singapore One-North, and Singapore Queenstown). Additionally, we created a deliberately failure-prone dataset (\emph{local dataset}) of around $1,000$ llets in a local urban and residential area to showcase our approach's failure-detection capability and hierarchical assessment. %

\subsection{Topological faults}
\begin{figure}
    \vspace{2mm}
    \centering
    \includegraphics[width=0.8\linewidth]{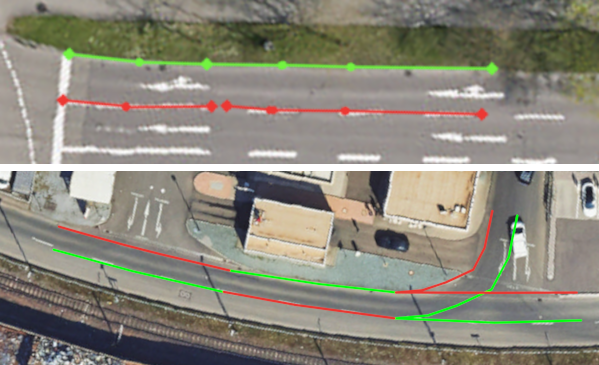}
    \caption{Example of unconnected (top) and misconnected llets (bottom). Background aerial image from Stadt Karlsruhe, Liegenschaftsamt.
    }
    \label{fig:connection_failure_lanelet_example}
\end{figure}

For detecting unconnected llets, the parameters $d_{max}$ and $\alpha_{max}$ are set to two meters and $30$ degrees, respectively. This results in the detection of 27 unconnected llets in the local dataset, all of which should have been connected to correctly model the topology (see Fig.~\ref{fig:connection_failure_lanelet_example} top). 
Within the local dataset, ten misconnections are identified. These issues stem from two leading causes: mislabeled llet boundaries (see Fig.~\ref{fig:connection_failure_lanelet_example} bottom) and bidirectional roads modeled as single llets. The local dataset also contains 24 llets with invalid boundary counts. In the nuScenes dataset, our approach yields six misconnections and four semiconnected llets, introduced by the automatic creation of llets.
Although no llet with crossing boundaries is found in the evaluation data, the detection of these faults is proven using artificially crafted llets.

\subsection{Geometric Faults}

To detect geometric and contextual faults in the local dataset, 50 bootstrapped subsamples are used for training, and hyperparameters are selected based on prior testing. For hyperparameters not listed, the default value from the scikit-learn \cite{scikit-learn} implementation is used. For the iForest, the number of iTrees is set to 100, while the number of maximum samples per iTree is set to $\psi = 512$. For the LOF, the number of neighbors is set to $k = 30$, and each feature is standardized to improve distance comparisons between features.

\begin{figure}
    \vspace{2mm}
    \centering
    \includegraphics[width=1\linewidth]{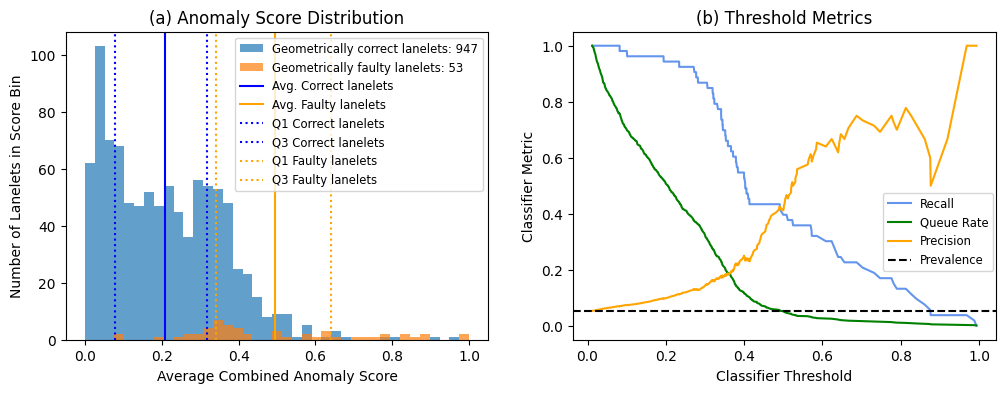}
    \caption{(a) Histogram of average combined anomaly scores, highlighting that faulty samples tend to exhibit higher anomaly scores than geometrically correct ones. (b) Classifier metrics as a function of the anomaly-score threshold, where all lanelets with scores above the threshold are classified as faulty.}
    \label{fig:plot_geom_detect_perform_metrics}
\end{figure}

The distribution of the combined anomaly score (Eq. \ref{eq:score_combined}) for llets with correct and faulty geometries in the local dataset is shown in Fig. \ref{fig:plot_geom_detect_perform_metrics}, together with performance metrics for different classification thresholds. The results indicate that faulty and correct llets cannot be cleanly separated based solely on their average combined anomaly score. The significant predominance of correct llets causes the precision of faulty llet detection to drop rapidly as the classification threshold is lowered. However, the plots also show that, on average, geometrically faulty llets exhibit substantially higher average combined anomaly scores, indicating that the score can serve as a valuable proxy for assessing geometric correctness.

\begin{figure*}
    \vspace{2mm}    
    \centering
    \begin{subfigure}[b]{0.13\textwidth}
        \centering
        \includegraphics[width=\textwidth]{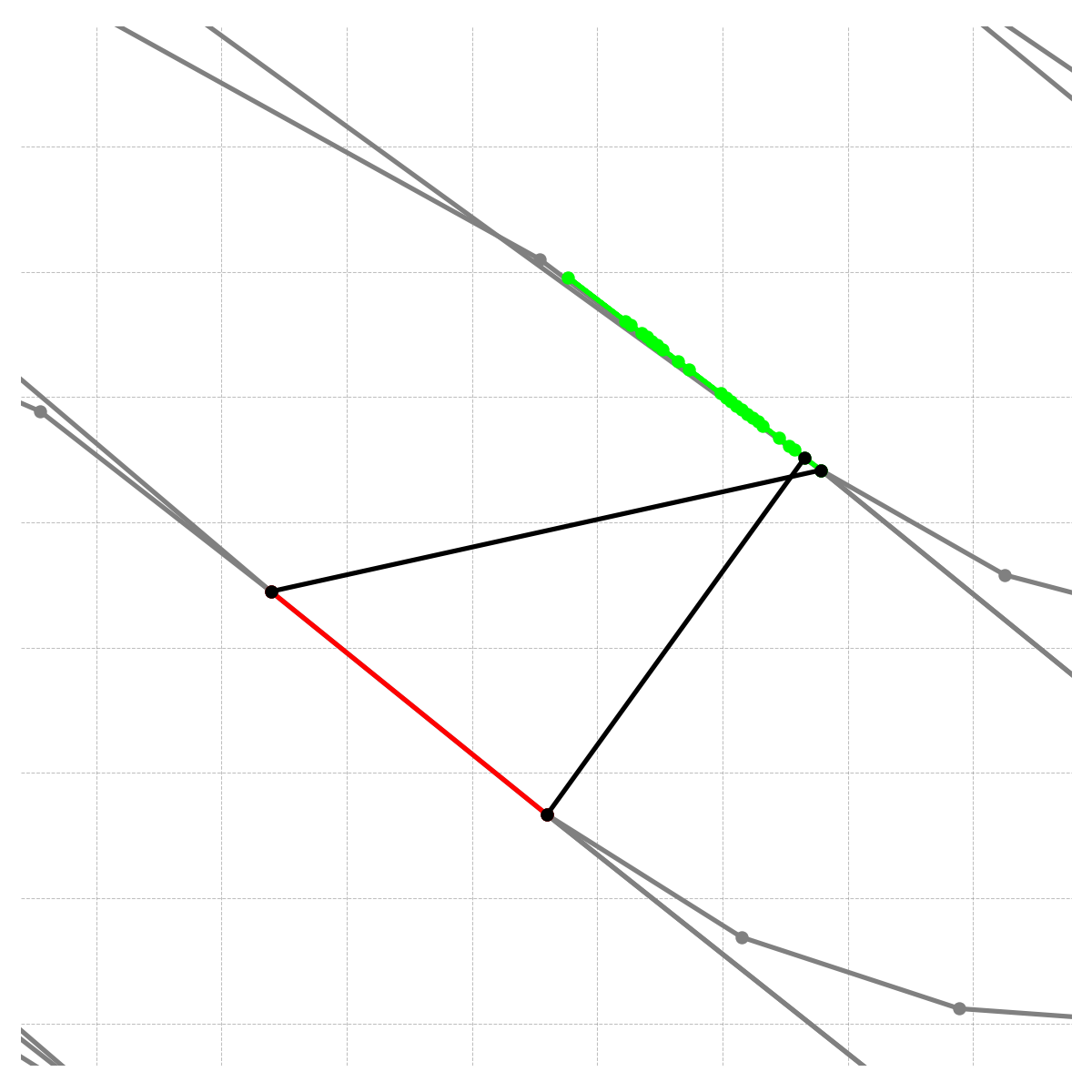}
        \caption{\#13427 in Boston Seaport}
        \label{fig:geometric_boston_1}
    \end{subfigure}
    \hfill
    \begin{subfigure}[b]{0.13\textwidth}
        \centering
        \includegraphics[width=\textwidth]{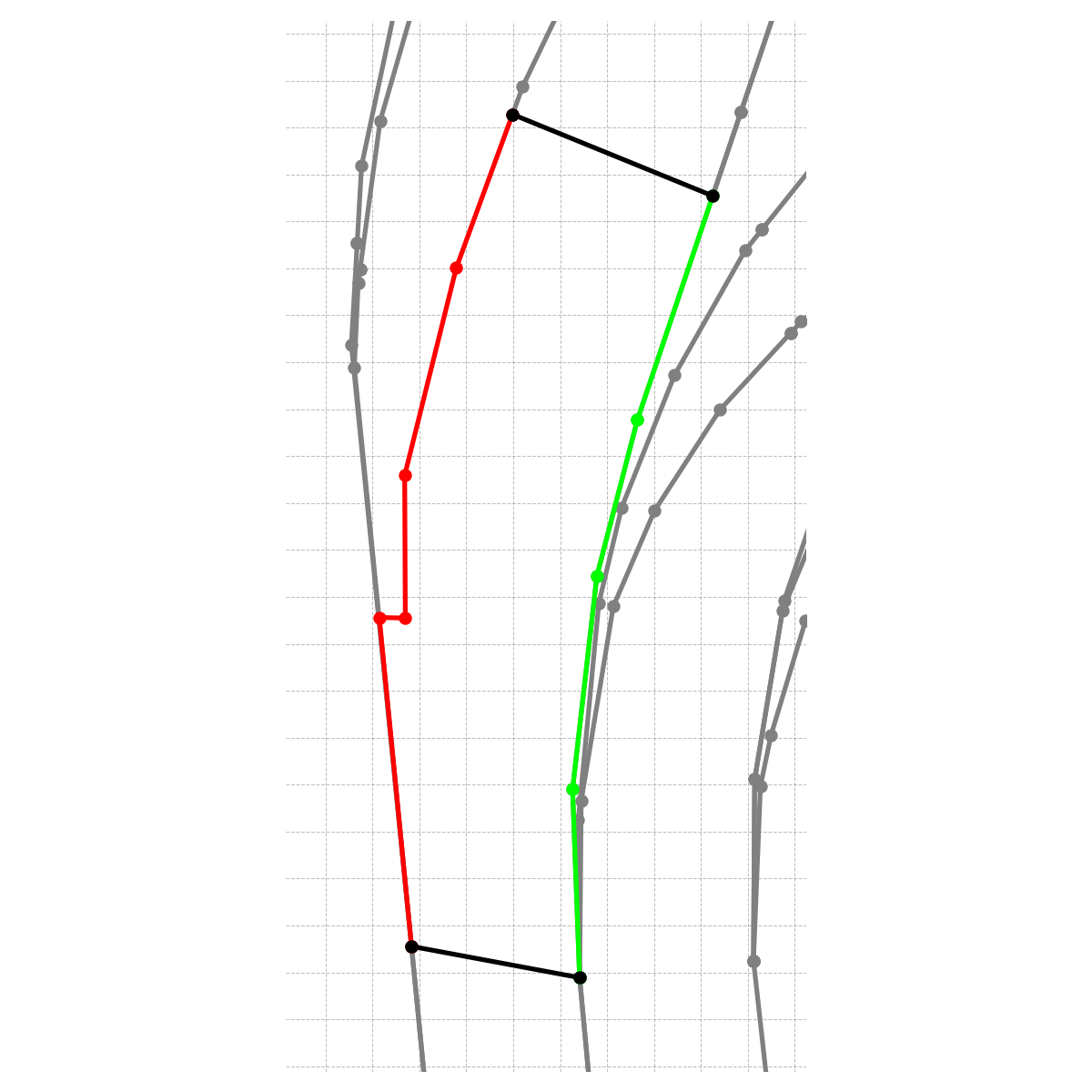}
        \caption{\#50079 in Boston Seaport}
        \label{fig:geometric_boston_2}
    \end{subfigure}
    \hfill
    \begin{subfigure}[b]{0.13\textwidth}
        \centering
        \includegraphics[width=\textwidth]{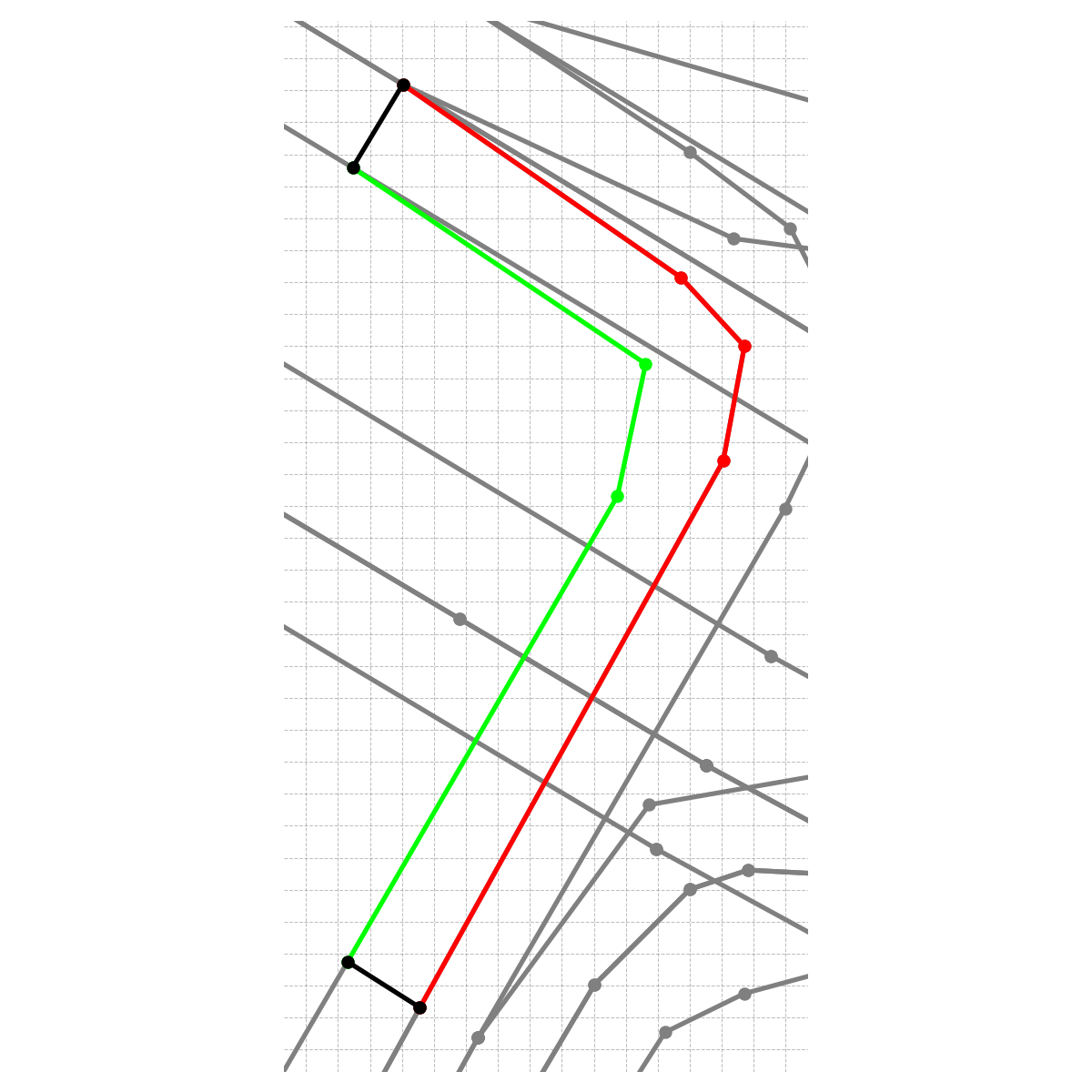}
        \caption{\#54940 in Boston Seaport}
        \label{fig:geometric_boston_3}
    \end{subfigure}
    \hfill
    \begin{subfigure}[b]{0.13\textwidth}
        \centering
        \includegraphics[width=\textwidth]{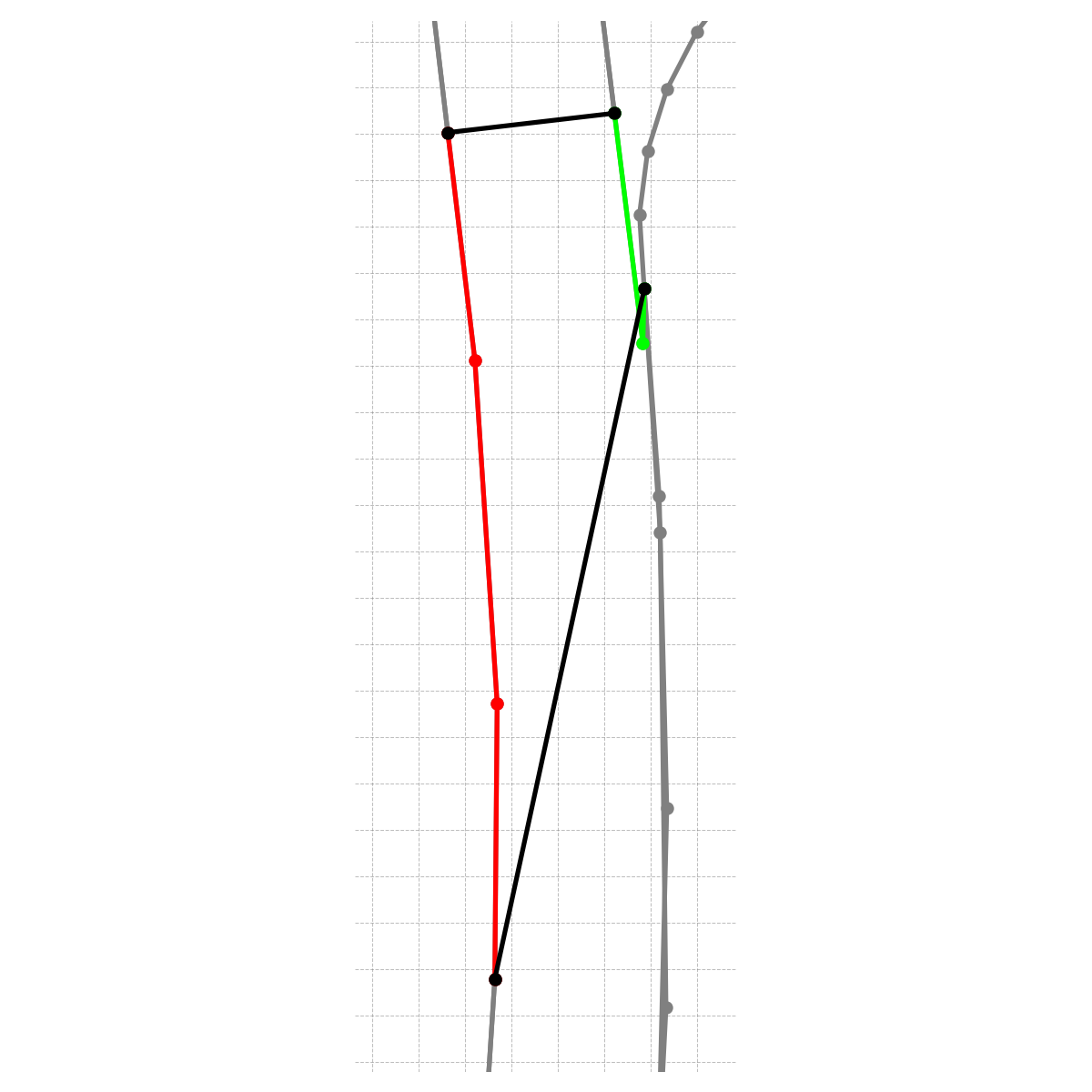}
        \caption{\#41005 in Singapore One-North}
        \label{fig:geometric_sinagpore_1}
    \end{subfigure}
    \hfill
    \begin{subfigure}[b]{0.13\textwidth}
        \centering
        \includegraphics[width=\textwidth]{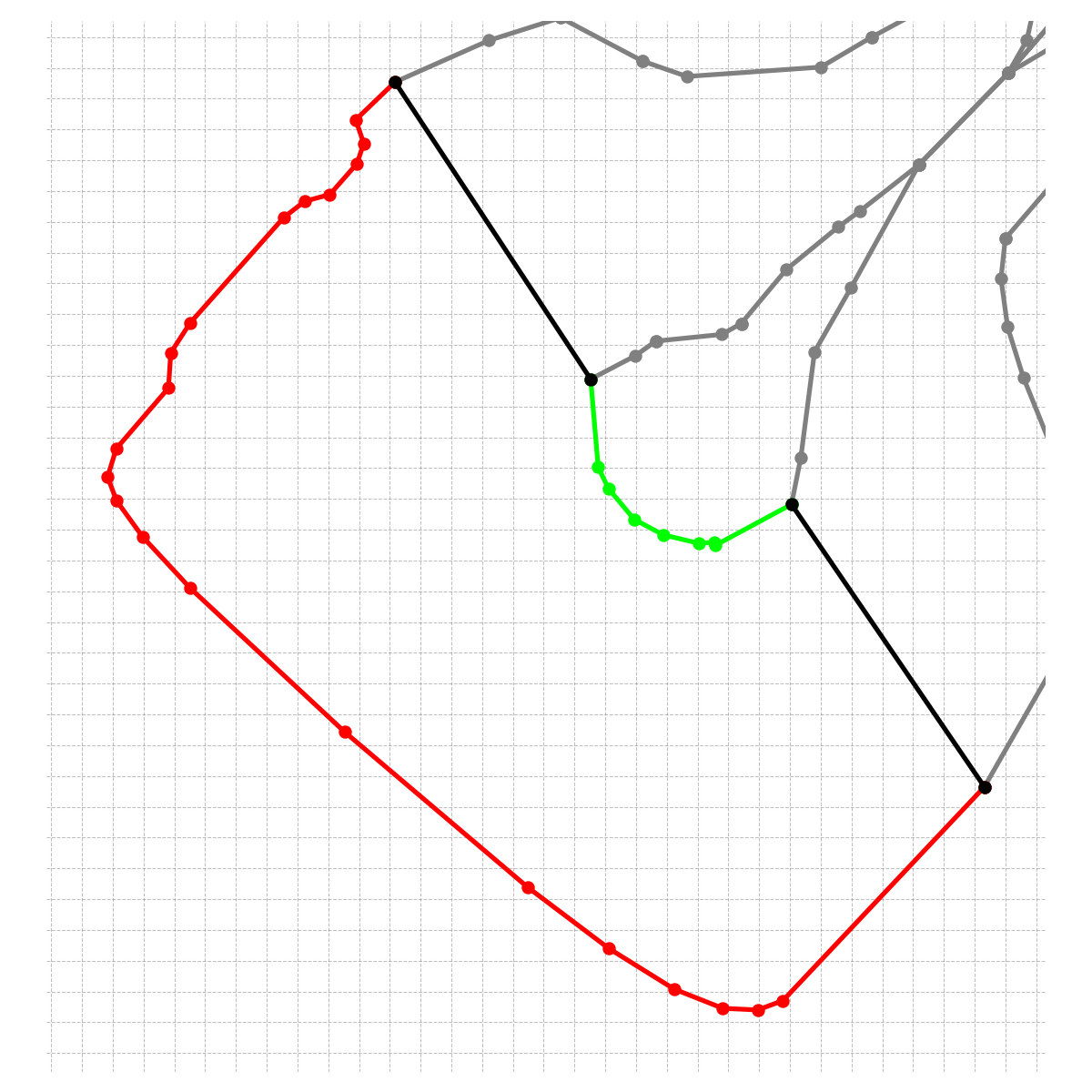}
        \caption{\#13605 in Singapore Queenst.}
        \label{fig:geometric_singapore_2}
    \end{subfigure}
    \hfill
    \begin{subfigure}[b]{0.13\textwidth}
        \centering
        \includegraphics[width=\textwidth]{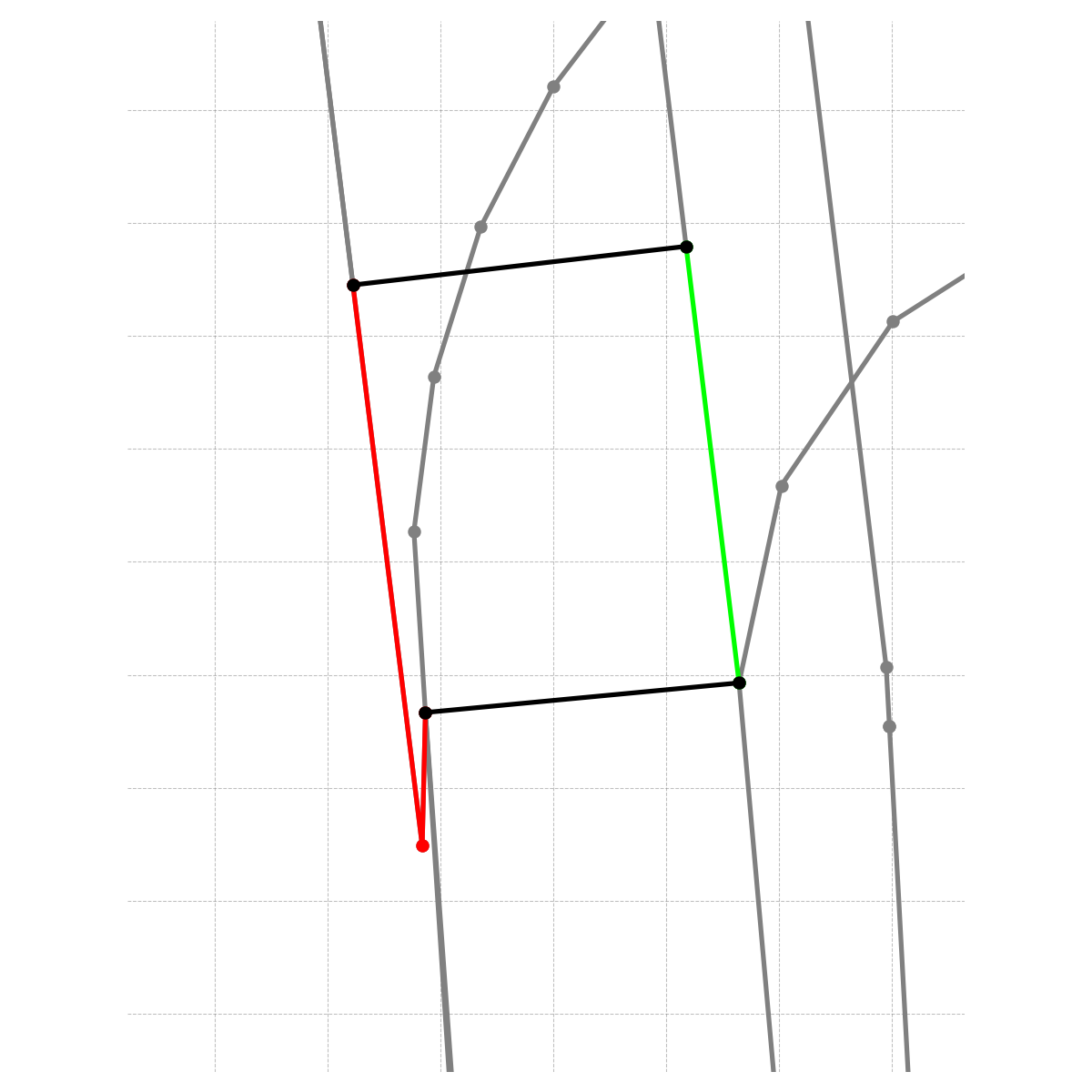}
        \caption{\#41007 in Singapore One-North}
        \label{fig:geometric_singapore_3}
    \end{subfigure}
    \vspace{3mm}
    \caption{Top geometric failures in the public nuScenes llet dataset. (a)-(c) and (d)-(f) show the three top outliers in Boston (right-hand traffic) and Singapore (left-hand traffic), respectively. Failure llet is shown with left (red) and right (green) borders. Endpoints are connected with black lines. Connecting llets are depicted in grey. The reference grid in the background has a resolution of $1\text{ m} \times 1\text { m}$.}
    \label{fig:nuscenes_geometric_failures}
\end{figure*}

The automatic generation of llets in the nuScenes dataset relies on the road geometry provided by nuScenes. The generation process needs to handle exceptional cases correctly, so that failures are not reflected in the llets. Despite such efforts, failures are also present in the nuScenes llets. 
Because of the large number of llets, some of these failures stay undiscovered. Still, our approach revealed several geometric defects in the llets. Prominent examples are shown in Fig.~\ref{fig:nuscenes_geometric_failures}. Here, Fig.~\ref{fig:geometric_boston_1}, \ref{fig:geometric_boston_2}, \ref{fig:geometric_sinagpore_1}, \ref{fig:geometric_singapore_3} have defective borders, e.g., unordered connecting points, abnormal boundary length, or shape. \ref{fig:geometric_boston_3} has a very sharp angle in the right border, and \ref{fig:geometric_singapore_2} has an unusual-shaped left border.

\subsection{Contextual Faults}
\begin{figure}
    \centering
    \includegraphics[width=0.8\linewidth]{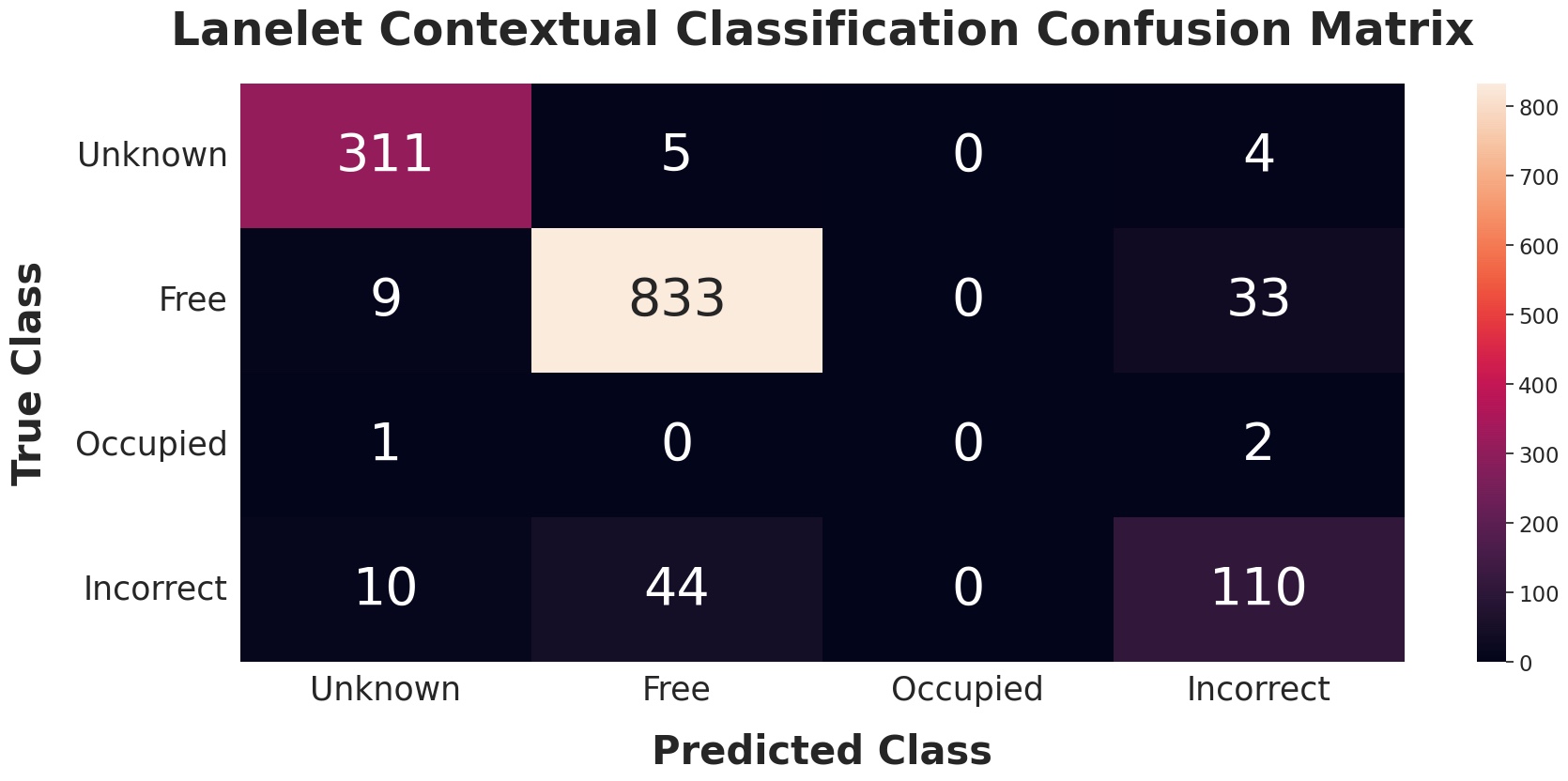}
    \caption{Confusion matrix showing the correct and incorrect classification of llets based on the occupancy grid.}
    \label{fig:confusion_matrix}
\end{figure}

For evaluating the contextual fault detection mechanism, the datasets were labeled. The datasets were split into $80\%$ for training and $20\%$ for testing.
While the random forests yield good results in identifying unknown, free, and occupied llets, the correct classification of incorrectly placed llets as such rather than as occupied llets proved challenging in both the nuScenes and the local dataset (see Fig.~\ref{fig:confusion_matrix}). However, the overall test accuracy and precision are $0.9207$ and $0.9164$, respectively. The test recall is $0.9207$, and the F1 score is $0.9183$. However, the test recall for the incorrect class is $0.6707$.
The methodology employed exclusively utilizes occupancy probability distribution analysis, disregarding the geometric characteristics of the occupied cells. This results in a somewhat unreliable differentiation between acceptable occupancies, such as parked cars or branches, and problematic occupancies, such as lampposts. Furthermore, misplaced llets are very rare (if at all) in the public nuScenes dataset.

\subsection{Hierarchical Framework}
\begin{figure}
    \vspace{2mm}
    \centering
    \includegraphics[width=0.5\linewidth]{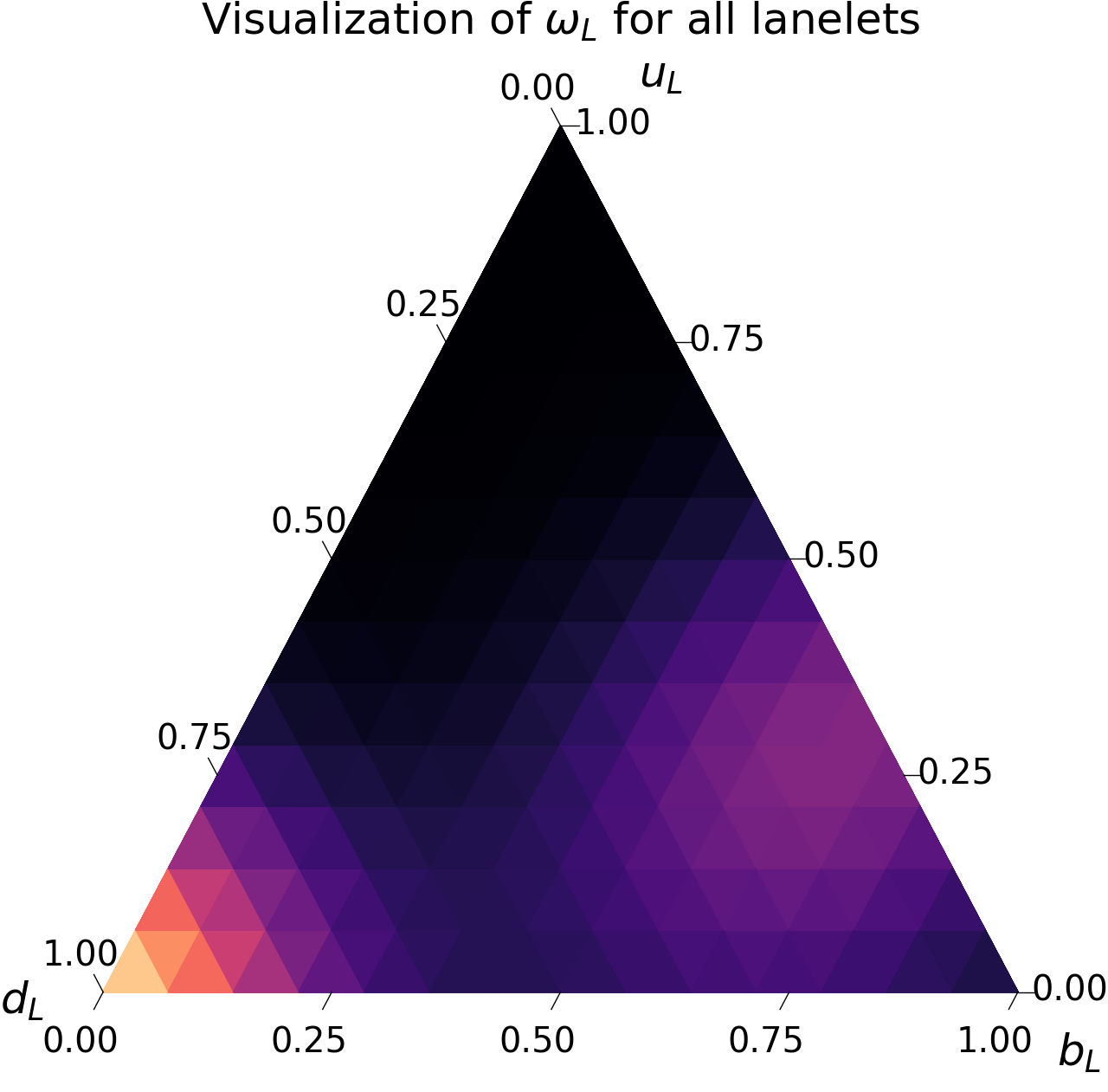}
    \caption{A heatmap of the opinions $\omega_L$ for all llets in a ternary plot. Light regions mean a high density of opinions, and darker areas show their absence. Two clusters are visible for faulty llets in the bottom left, and a cluster for functioning llets but with higher uncertainty on the right.}
    \label{fig:opinion_heatmap}
\end{figure}

The fusion of the individual assessment opinions into an overall functionality statement $\omega_L$ for each llet $L$ in a hierarchical fashion shows two well-separated clusters in Fig.~\ref{fig:opinion_heatmap}. The cluster in the bottom-left corner corresponds to faulty llets. These are detected with low uncertainty. Note that the dataset contains many faulty llets, which are reflected in the heatmap. The uncertainty is low, since the calculated anomaly and classification scores show low variance, resulting in a narrow fitted Beta PDF. The cluster with functioning llets on the right of Fig.~\ref{fig:opinion_heatmap} is more spread out, which is explained by the addition of uncertainty during the deduction from $\omega_{L,\phi}, \omega_{L,\tau}, \omega_{L, \kappa}$ to $\omega_L$. This is deliberately chosen because failures not captured by the model might still be present, even if all individual assessments report a functioning llet.

\section{Conclusion}
\label{sec:conclusion}
This article provides a method for hierarchically assessing the functionality of an HD map for AD. Different techniques are employed, e.g., rule-based approaches and outlier detection, as well as classification, together with the map itself and external data, to assess the functionality of map elements. These statements are transformed into SL opinions using a novel method that models uncertainty by fitting a Beta PDF to bootstrap-resampled anomaly scores and classification values. A hierarchical framework based on SL is presented, which enables a combined assessment. The approach is evaluated on a public and a local dataset. Future work might address this method by employing additional external data.

\section*{Acknowledgment}
This work is co-funded within the European Regional Development Fund (ERDF) 2021-2027 by the European Union and the State of Baden-Württemberg under the ERDF Programme Baden-Württemberg [further information: https://efre-bw.de/]. It is conducted as part of the RegioWIN 2030 project "Last Mile City Lab – Testing Ground for Urban Logistics". The views and conclusions expressed in this publication are solely those of the authors and do not necessarily reflect the views of the European Union, the State of Baden-Württemberg, or the granting authorities. Neither the European Union, the State of Baden-Württemberg, nor the granting authorities can be held responsible for them.

\balance
\bibliographystyle{IEEEtran}
\bibliography{references.bib}

\end{document}